\documentclass[letterpaper]{article} 
\usepackage{aaai2027}  
\usepackage[hyphens]{url}  
\usepackage{graphicx} 
\usepackage{amsmath}
\usepackage{amssymb}
\usepackage{subcaption}
\usepackage[table]{xcolor} 
\usepackage{algorithm}
\usepackage{algpseudocode}
\usepackage{natbib}  
\usepackage{caption} 
\usepackage{newfloat}
\usepackage{listings}
\DeclareCaptionStyle{ruled}{labelfont=normalfont,labelsep=colon,strut=off} 
\floatstyle{ruled}
\newfloat{listing}{tb}{lst}{}
\floatname{listing}{Listing}

\usepackage{booktabs}

\title{IMPACT: Importance-Aware Prefix Alignment for Cross-Tokenizer Knowledge Distillation}
\author{
    Hoang Tran Vuong\textsuperscript{\rm 1}\equalcontrib,
    Pham Khanh Chi\textsuperscript{\rm 1}\equalcontrib,
    Linh Ngo Van\textsuperscript{\rm 1}\corresponding,\\
    Ngoc-Thanh Dinh\textsuperscript{\rm 2}\corresponding,
    Thien Huu Nguyen\textsuperscript{\rm 3}
}
\affiliations{
    \textsuperscript{\rm 1}Hanoi University of Science and Technology, Hanoi, Vietnam\\
    \textsuperscript{\rm 2}VinUniversity, Hanoi, Vietnam\\
    \textsuperscript{\rm 3}University of Oregon, Eugene, Oregon, USA\\
    tranvuonghoang208@gmail.com,
    phamkhanhchi0406@gmail.com,
    linhnv@soict.hust.edu.vn,\\
    thanh.dn@vinuni.edu.vn,
    thienn@uoregon.edu
}

\begin{document}

\maketitle

\begin{abstract}
Knowledge distillation is an effective approach for compressing large language models, but most existing methods assume that teacher and student share the same tokenizer. When tokenizers differ, the same text is segmented differently, making token-level transfer unstable; differences in model depth further complicate intermediate-layer supervision. Existing cross-tokenizer distillation methods have made important progress by aligning output distributions or token sequences, but they still overlook how intermediate representations should be transferred across models. In this work, we propose IMPACT, an importance-aware objective for cross-tokenizer distillation. IMPACT first learns a vocabulary projection, initialized from overlapping vocabulary items, to map teacher representations into the student space. It then identifies informative teacher layers using Block Influence and reweights their supervision accordingly. Finally, it aligns each student token with the teacher's contextual update over the same raw-text interval through boundary-interpolated prefix increment alignment. The resulting objective is architecture-agnostic and can be integrated with existing cross-tokenizer distillation methods. Extensive experiments on instruction-following benchmarks show that IMPACT yields consistent improvements across datasets, teacher-student pairs, enabling more effective distillation for diverse LLM families.
\end{abstract}


\section{Introduction}

Recent advances in Large Language Models (LLMs) have driven significant progress across a wide range of Natural Language Processing (NLP) tasks \citep{bai2023qwen}. However, training and inference with these models demand substantial computational resources, limiting their deployment in resource-constrained environments. Knowledge Distillation (KD) has emerged as a prominent model-compression technique, designed to transfer knowledge from a high-performing teacher model to a compact student model \citep{hinton2015distillingknowledgeneuralnetwork}. Despite the success of conventional KD in training student models \citep{yang2025survey, vuong-etal-2026-survey}, these methods largely assume tokenizer and vocabulary consistency between teacher and student. Once this assumption is violated, two persistent challenges arise: \emph{tokenizer mismatch} and \emph{depth mismatch}.

Cross-tokenizer Knowledge Distillation (CTKD) has recently emerged to address these issues. Existing CTKD methods bridge vocabulary discrepancies either at the distribution level, by aligning output distributions through optimal transport or shared projection spaces \citep{boizard2025crosstokenizerdistillationuniversallogit, cui2024multi, zhang2024dualspaceknowledgedistillationlarge, zhang2025dual}, or at the sequence level, by aligning token spans through edit-distance matching, approximate likelihood estimation, dynamical mapping, or co-occurrence-based token correspondence \citep{wan2024knowledgefusionlargelanguage, minixhofer2025alm, Chen2025CDM}. More recent methods explore alternative transfer mechanisms, such as residual representation learning \citep{On2026ResidualKD}. These methods remain sensitive to tokenization mismatches. SRA instead aligns robust spans, attention-weighted token averages \citep{Dao2026SRA}, but this aggregation discards intra-span order, and its geometric regularizer preserves only inter-span positions.


When teacher and student have different depths, most distillation methods rely on heuristic layer correspondences - one-to-one, every-$k$, or learned mixing - but no fixed strategy is consistently optimal across settings \citep{udagawa2023comparative}. In parallel, pruning studies reveal that a small subset of transformer blocks dominates model behavior \citep{men2024shortgpt}. Motivated by these observations, we propose \textbf{IMPACT}, an importance-aware objective for cross-tokenizer distillation. To address depth mismatch, we rank teacher layers using Block Influence (BI) \citep{men2024shortgpt, zhong2024blockpruner}, retain the most informative ones, and reweight their supervision according to importance. To address representation mismatch, we learn a projection from the teacher hidden space to the student hidden space, initialized using overlapping tokens from the two vocabularies. Finally, to resolve tokenizer mismatch, we introduce a new alignment objective that operates on raw-text intervals: instead of aligning a student token to a bag of teacher tokens inside its span, we align it to the teacher's \emph{contextual increment} over exact same text interval. Our main contributions are summarized as follows:
\begin{itemize}
    \item We introduce \textbf{IMPACT}, a plug-in objective combining a vocabulary projection initialized from overlapping tokens with BI-based teacher-layer selection and reweighting, enabling intermediate-layer transfer across models with different depths and hidden dimensions.
    \item We propose a boundary-interpolated prefix increment alignment that addresses tokenizer mismatch by aligning each student token with the teacher's contextual increment over the same raw-text interval, rather than a weighted bag of teacher tokens.
    \item Extensive experiments on instruction-following benchmarks show that IMPACT integrates into recent cross-tokenizer distillation methods and consistently strengthens their performance across datasets and teacher--student pairs.
\end{itemize}

\section{Related Work}

\paragraph{Knowledge Distillation.}
Knowledge Distillation (KD) \citep{hinton2015distillingknowledgeneuralnetwork} initially focuses on matching output distributions between teacher and student, then extended to intermediate representations: DistilBERT, TinyBERT, and MiniLM supervise hidden states and attention patterns under the shared tokenizer assumption \citep{jiao2020tinybert,wang2020minilmdeepselfattentiondistillation}. This assumption persists even in modern generative KD \citep{gu2024minillmknowledgedistillationlarge, ko2024distilllm}. Cross-tokenizer Knowledge Distillation (CTKD) removes this assumption and introduces two difficulties: (i) \emph{tokenizer mismatch} and (ii) \emph{depth mismatch}. Prior work addresses tokenizer mismatch via unified output projections \citep{zhang2024dualspaceknowledgedistillationlarge}, edit-distance sequence alignment \citep{wan2024knowledgefusionlargelanguage}, cross-tokenizer distribution matching \citep{boizard2025crosstokenizerdistillationuniversallogit,cui2024multi}, or approximate likelihood/dynamic alignment and DWA \citep{minixhofer2025alm, Chen2025CDM, vu-etal-2026-dwa}. More recent methods target segmentation directly: SRA \citep{Dao2026SRA} uses a span-level reward for stability under extreme divergence while E-SCOT \citep{liu2026entropyaware} mitigates negative transfer under low vocabulary overlap by combining span-anchored lexical alignment with R\'{e}nyi-entropy adaptive reweighting. MCW-KD \citep{hoang2026mcw} aligns final hidden states and output distributions through multiple cost matrices in a Wasserstein objective. 
These methods improve student model's performance, but they do not directly model how the teacher's internal representation changes over the exact raw text interval covered by each student token. Our work addresses this gap through interval-level alignment of contextual increments.
\paragraph{Layer Selection Strategies.} When teacher and student have different depths, most distillation methods rely on heuristic layer correspondences. FitNets pioneered one-to-one alignment, mapping student layers to the teacher's last-$k$ or every-$k$ layers \citep{romero2015fitnets, Sun2019PatientKD, jiao2020tinybert}. Later work relaxed this via many-to-many alignment \citep{li2020bertemd}, randomized or search-based mappings \citep{haidar2022railkd, jiao2021elm}, and learned mixing across depths \citep{Passban2021ALPKD, lin2023lad}, though no fixed strategy is consistently optimal \citep{udagawa2023comparative}. Separately, pruning studies show that only a subset of transformer layers or blocks drives most of a model's functional computation \citep{men2024shortgpt, zhong2024blockpruner}, and \citet{nepal2025layer} find this layer importance is fixed during pre-training and invariant to post-training alignment -- a stable property of the model rather than an artifact of fine-tuning. These findings motivate selection strategies that explicitly account for layer importance, the approach we develop in Section Method.
\section{Background}
\paragraph{Knowledge Distillation. }


In its standard form, KD matches the student output distribution
to the teacher. With a temperature $\tau$, the standard objective typically uses
\begin{equation}
\mathrm{KL}\bigl(\sigma(z_T/\tau)\,\|\,\sigma(z_S/\tau)\bigr)
\end{equation}
combined with the student language-modeling loss. This formulation 
assumes teacher and student share the same tokenizer; when tokenizers 
differ, the two models may segment the same raw text differently, 
making direct output matching unreliable.

\paragraph{Block Influence. }

BI \citep{men2024shortgpt} quantifies how strongly each layer 
transforms its input by the average cosine dissimilarity between 
consecutive hidden states:
\begin{equation}
\mathrm{BI}_i
= 1 - \mathbb{E}_{\mathbf{X},t}\!\left[
\frac{\mathbf{X}_{i,t}^{\top}\mathbf{X}_{i+1,t}}
{\|\mathbf{X}_{i,t}\|_2\,\|\mathbf{X}_{i+1,t}\|_2}
\right]
\label{eq:bi}
\end{equation}
A larger BI score indicates a stronger transformation; a smaller 
score suggests the layer's output remains close to its input. 
We use BI as a signal to identify which teacher layers should 
contribute most to distillation.
\section{Method}

\begin{figure*}[t!]
    \centering
    \includegraphics[width=1\linewidth]{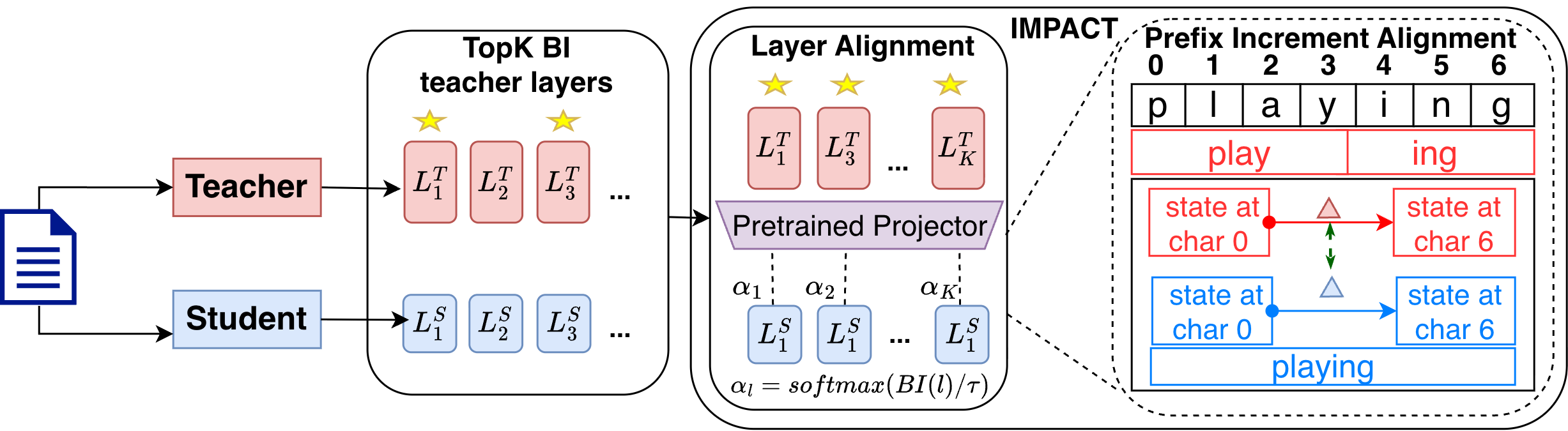}
    \caption{Overview of IMPACT. Top-K teacher layers are selected by Block Influence (BI), projected into the student space, and aligned by relative depth. Each student token is supervised by the teacher's prefix-state increment over the same raw-text interval, weighted by BI scores $\alpha_l$.}.
    \label{fig:overview}
\end{figure*}

In this work, our distillation setting is under two practical challenges: \emph{tokenizer mismatch} and \emph{depth mismatch}. Our method has three components: a \emph{Vocabulary Projection} that maps teacher representations into the student hidden space; \emph{Block Influence} (BI) scores that select and reweight the top-\emph{K} most informative teacher layers, aligned to student layers via relative depth; and a new alignment objective that matches each student token to the teacher's contextual update over the exact same raw-text interval. Together, these components enable knowledge transfer across models that differ in both tokenization and depth, as shown in Figure~\ref{fig:overview}.

\subsection{Preliminaries and Notation}
Given a training set $D=\{(x^i, y^i)\}_{i=1}^n$, the same raw text $x$ is tokenized by the teacher and student model into
\[
[x_1^{T}, x_2^{T}, \dots, x_M^{T}]
\quad\text{and}\quad
[x_1^{S}, x_2^{S}, \dots, x_N^{S}]
\]
respectively, where $M \neq N$ in general. Each token is associated with its character- or byte-level offsets in the raw text. For teacher token $x_j^T$, we denote its text interval by $[a_j^T, b_j^T)$, and for student token $x_i^S$, we denote its interval by $[a_i^S, b_i^S)$. The teacher has $L_T$ layers, hidden size $d_T$, and vocabulary $V_T$, while the student has $L_S$ layers, hidden size $d_S$, and vocabulary $V_S$. At teacher layer $l$, let $h_{T,j}^{(l)} \in \mathbb{R}^{d_T}$ denote the prefix hidden state after consuming the first $j$ teacher tokens. Similarly, at student layer $m$, let $u_{S,i}^{(m)} \in \mathbb{R}^{d_S}$ denote the prefix hidden state after consuming the first $i$ student tokens.

\subsection{Vocabulary Projection}
\label{section3.3}
\begin{figure}[t!]
    \centering
    \includegraphics[width=1.0\linewidth]{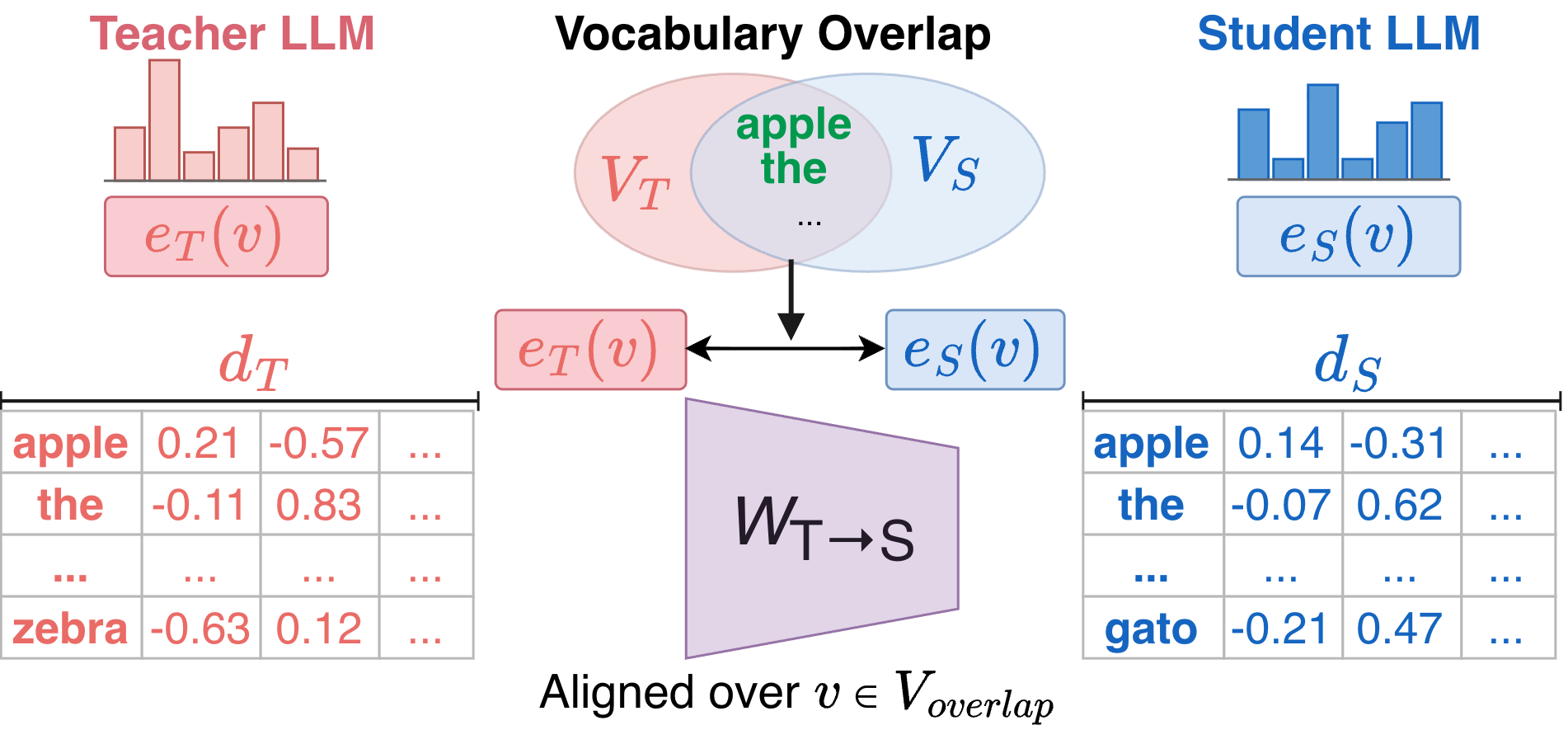}
    \caption{Training the projection for a stable initialization during distillation.}
    \label{fig:projection}
\end{figure}
A basic challenge in CTKD is that teacher and student hidden states are not directly comparable, differing in tokenizer, vocabulary, and hidden dimensionality. Many recent methods bridge this via a learned projection or cross-model mapping \citep{zhang2025dual, Chen2025CDM}, typically initialized randomly and trained jointly with the distillation objective. This random initialization can destabilize early training, since the student must match teacher features before the two spaces are meaningfully connected. We instead initialize the projection from the vocabulary overlap, providing natural anchors shared by both models. Let $V_{\text{overlap}} = V_T \cap V_S$ be the set of shared vocabulary items. For each token $v \in V_{\text{overlap}}$, let $e_T(v) \in \mathbb{R}^{d_T}$ and $e_S(v) \in \mathbb{R}^{d_S}$ denote the teacher and student token embeddings. Using a row-vector convention, we learn a linear mapping \(W_{T\rightarrow S} \in \mathbb{R}^{d_T \times d_S}\) by solving:
\begin{equation}
\begin{aligned}
\min_{W_{T\rightarrow S}} \quad
& \sum_{v \in V_{\text{overlap}}}
\left\|
e_S(v)-e_T(v)W_{T\rightarrow S}
\right\|_2^2 \\
& + \lambda \|W_{T\rightarrow S}\|_F^2
\end{aligned}
\label{eq:vocab_projection}
\end{equation}
As shown in Figure \ref{fig:projection}, this pre-trained projection provides a stable initialization for distillation by encouraging the projected teacher space to agree with the student space on vocabulary items that already share the same lexical identity. During training, every teacher prefix state is mapped into the student hidden space as $u_{T,j}^{\,l}=h_{T,j}^{(l)}W_{T\rightarrow S}\in\mathbb{R}^{d_S}$. After this mapping, teacher and student states can be compared directly in a common hidden space without introducing an additional alignment module for dimensionality mismatch.

\subsection{Importance-Aware Layer Selection}
\label{sub:teacher_layer_importance}

Fixed layer correspondences - one-to-one, every-$k$, or one-to-all - 
implicitly treat all teacher layers as equally informative
(Section Related Work), an assumption at odds with evidence that only a subset
of layers drives most of a model's functional computation. Motivated by this, we use Block Influence (BI) \citep{men2024shortgpt} to rank teacher layers by their estimated functional importance and restrict distillation to the top-$K$ layers:
\begin{equation}
        I_T = \operatorname{TopK}(\operatorname{BI})
\end{equation}
BI scores are computed once on a small calibration set prior to training and held fixed throughout distillation. Each selected teacher layer $l \in I_T$ is then mapped to a student layer via relative depth $g(l) = \left\lceil \frac{l \, L_S}{L_T} \right\rceil $, which preserves approximate depth correspondence between two architectures without requiring any learned alignment.

Beyond selection, we weight each chosen layer's contribution proportionally to its BI score. Specifically, we compute a normalized weight via a softmax over the selected layers:
\begin{equation}
    \alpha_l = \frac{\exp\!\left(\operatorname{BI}(l)/\tau\right)}{\sum_{r \in I_T} \exp\!\left(\operatorname{BI}(r)/\tau\right)}, \qquad l \in I_T
    \label{eq:layer_weight}
\end{equation}
where $\tau$ is a temperature parameter that controls the sharpness of the distribution. These weights do not change which student layer is supervised, only how strongly each selected teacher layer contributes. Consequently, the student learns most from layers that are demonstrably important to the teacher, rather than receiving diluted supervision spread uniformly across redundant and informative layers.

\subsection{Prefix Increment Alignment}
\label{section3.4}

\begin{figure}[t!]
    \centering
    \includegraphics[width=1\linewidth]{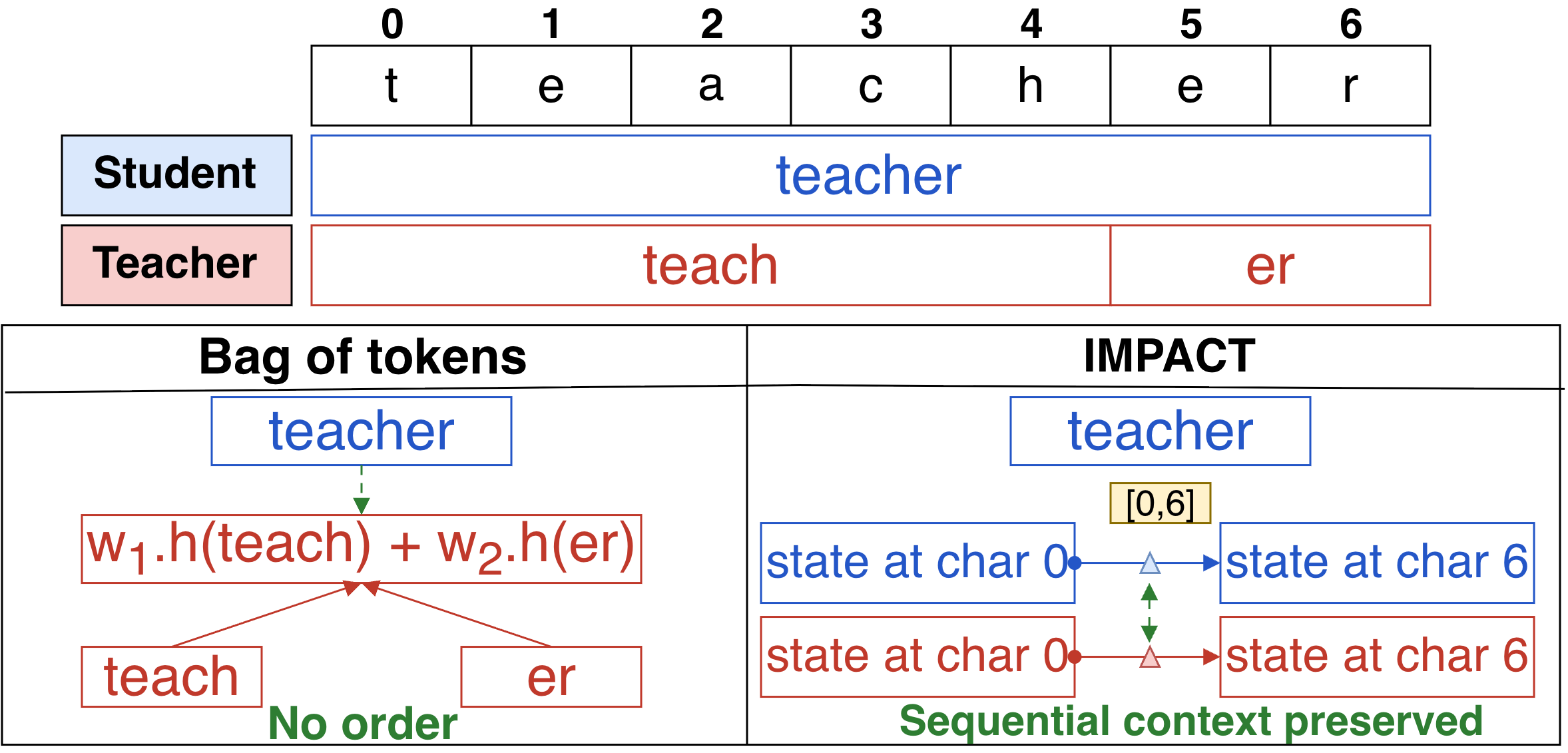}
    \caption{Bag-of-tokens (left) loses token order by weighted averaging; IMPACT (right) preserves it via prefix-state increments over the same interval.}
    \label{fig:prefix}
\end{figure}

Tokenizer mismatch arises because teacher and student may partition the same raw text into different token sequences. A common span-based solution collects the teacher tokens overlapping a student token and reduces them to a weighted average, but this treats the span as a bag of tokens: it ignores sub-token order, collapses the span into a single point target, and fails to explicitly represent how the covered text changes the contextual state. We instead align each student token with the teacher's prefix-state increment over the exact text interval it covers. For a student token $x_i^S$, the target is defined over the interval $[a_i^S,b_i^S)$ rather than over a selected set of teacher tokens. This shifts the alignment from tokenizer-specific token identities to a text-grounded update in context, as shown in Figure \ref{fig:prefix}.

Let $c$ be a text boundary. If $c$ coincides with a teacher token boundary, we use the corresponding teacher prefix state directly. If $c$ falls strictly inside teacher token $x_j^T$, i.e., $a_j^T < c < b_j^T$, we obtain the teacher state at $c$ by linear interpolation:
\begin{equation}
\hat{u}_T^{\,l}(c)
=
\frac{b_j^T-c}{b_j^T-a_j^T}\,u_{T,j-1}^{\,l}
+
\frac{c-a_j^T}{b_j^T-a_j^T}\,u_{T,j}^{\,l}
\label{eq:boundary_interp}
\end{equation}
This interpolation gives a boundary-consistent teacher state even when a student token begins or ends in the middle of a teacher token. For a student token $x_i^S$ with text interval $[a_i^S,b_i^S)$, we then define the teacher target at layer $l$ as the teacher prefix increment over that interval:
\begin{equation}
\begin{aligned}
\Delta_{T,i}^{\,l}
&=
\hat{u}_T^{\,l}(b_i^S)-\hat{u}_T^{\,l}(a_i^S)\\
\Delta_{S,i}^{\,g(l)}
&=
u_{S,i}^{(g(l))}-u_{S,i-1}^{(g(l))}
\end{aligned}
\label{eq:increments}
\end{equation}
Here, $\Delta_{T,i}^{\,l}$ is the teacher-side contextual update induced by the raw-text interval covered by $x_i^S$, and $\Delta_{S,i}^{\,g(l)}$ is the corresponding student update at the aligned layer. This formulation targets the quantity that should remain stable under re-tokenization: the contextual effect of a text span, rather than the identity of the individual tokens used to encode it. An important property of interval-level increments is additivity:
\begin{equation}
\Delta_T([a,c))=\Delta_T([a,b))+\Delta_T([b,c))
\end{equation}
This property makes the alignment robust to retokenization: whether the teacher splits a segment into several tokens or the student merges several into one, the target remains the increment over the same raw-text interval. This is precisely the behavior CTKD requires, where segmentation may differ but the underlying text and its contextual effect should stay comparable.


\subsection{Overall Objective}

The proposed alignment mechanism defines an auxiliary distillation loss, denoted by $\mathcal{L}_{\text{IMPACT}}$. For each selected teacher layer $l\in I_T$, we compare the student increment at layer $g(l)$ with the teacher increment over the same text interval using cosine distance:
\begin{equation}
\mathcal{L}_{\text{IMPACT}}
=
\sum_{l\in I_T}
\frac{\alpha_l}{N}
\sum_{i=1}^{N}
\left(
1-\cos\bigl(\Delta_{S,i}^{\,g(l)},\Delta_{T,i}^{\,l}\bigr)
\right)
\label{eq:ipact_loss}
\end{equation}
This objective preserves the importance-aware reweighting mechanism through $\alpha_l$, so teacher layers with larger BI scores contribute more strongly to training. Because $\mathcal{L}_{\text{IMPACT}}$ is defined independently of a particular base objective, it can be added to a broad range of cross-tokenizer distillation methods, such as methods based on dual-space matching, approximate likelihood matching, residual transfer, and span-level alignment \citep{zhang2025dual, minixhofer2025alm, On2026ResidualKD, Dao2026SRA}. Let $\mathcal{L}_{\text{base}}$ denote the loss of underlying CTKD method. Final training objective is:
\begin{equation}
\mathcal{L}
=
\mathcal{L}_{\text{base}}
+
\lambda_{\text{IMPACT}}\,\mathcal{L}_{\text{IMPACT}}
\label{eq:total_loss}
\end{equation}
where $\lambda_{\text{IMPACT}}$ controls the contribution of the proposed alignment loss. In our main experiments, we instantiate $\mathcal{L}_{\text{base}}$ with the DSKDv2 objective, motivated by the effectiveness of DSKDv2 in unifying teacher and student output distribution spaces through a shared language-model head \citep{zhang2025dual}. This yields the default IMPACT model reported in the \textbf{main results}.
We further evaluate the same loss on top of other recent baselines
in our\textbf{ baseline-integration analysis}, showing that the proposed
objective is not tied to a particular distillation formulation and
consistently improves performance across multiple teacher--student
pairs.

\section{Experiments}

\begin{table}[t!]
\centering
\renewcommand{\arraystretch}{1.15}
\setlength{\tabcolsep}{2.5pt}

\begin{tabular}{l|ccccc|c}
\toprule
\textbf{Methods} & \textbf{Dolly} & \textbf{S-NI} & \textbf{SelfInst} & \textbf{Dialog} & \textbf{Vicuna} & \textbf{Avg.} \\
\specialrule{1.0pt}{1.0pt}{1.0pt}

\multicolumn{7}{c}{\textit{Qwen1.5-1.8B} $\rightarrow$ \textit{GPT2-120M}} \\
\hline
Teacher     & 28.23 & 34.36 & 19.58 & 14.18 & 19.59 & 23.19 \\
\hline
SFT         & 23.78 & 7.81  & 6.78  & 8.29  & \textbf{17.04} & 12.74 \\
DSKD        & 24.26 & 17.15 & 10.07 & 10.03 & 15.25 & 15.35 \\
DSKDv2      & 24.37 & 20.37 & 10.89 & 9.83  & 15.52 & 16.20 \\
ALM         & 20.86 & 17.76 & 10.65 & 9.69  & 14.76 & 14.74 \\
SRA         & 22.73 & 19.85 & 10.72 & 10.84 & 16.23 & 16.07 \\
RKD         & 22.78 & 13.51 & 9.76  & 8.20  & 14.38 & 13.73 \\
E-SCOT      & 23.49 & 14.48 & 9.35  & 9.73  & 14.32 & 14.27 \\
\rowcolor{gray!15} \textbf{IMPACT} & \textbf{24.81} & \textbf{22.29} & \textbf{11.89} & \textbf{11.48} & 15.19 & \textbf{17.13} \\
\specialrule{1.5pt}{1.5pt}{1.5pt}

\multicolumn{7}{c}{\textit{Qwen2.5-7B-Instruct} $\rightarrow$ \textit{GPT2-1.5B}} \\
\hline
Teacher     & 28.49 & 39.87 & 24.67 & 16.86 & 20.48 & 26.07 \\
\hline
SFT         & 21.83 & 21.66 & 13.62 & 10.91 & 15.95 & 16.79 \\
DSKD        & 25.38 & 25.82 & 16.10 & 12.19 & 16.84 & 19.27 \\
DSKDv2      & 25.58 & 28.22 & \textbf{16.75} & 12.90 & 17.19 & 20.13 \\
ALM         & 24.07 & 23.05 & 13.54 & 11.02 & 15.40 & 17.42 \\
SRA         & 24.11 & 24.65 & 14.85 & 11.35 & 16.07 & 18.21 \\
RKD         & 21.79 & 20.26 & 14.72 & 9.92  & 14.73 & 16.28 \\
E-SCOT      & 25.46 & 24.92 & 14.84 & 12.27 & 16.15 & 18.73 \\
\rowcolor{gray!15} \textbf{IMPACT} & \textbf{27.31} & \textbf{29.35} & 16.65 & \textbf{13.16} & \textbf{17.44} & \textbf{20.78} \\

\bottomrule
\end{tabular}%

\caption{ROUGE-L scores (\%) averaged across 5 random seeds on multiple benchmarks for two teacher–student pairs. Best scores are bolded.}
\label{tab:unified_distillation_results}
\end{table}

\begin{table}[t!]
\centering
\renewcommand{\arraystretch}{1.15}
\setlength{\tabcolsep}{2.5pt}

\begin{tabular}{l|ccccc|c}
\toprule
\textbf{Methods} & \textbf{Dolly} & \textbf{S-NI} & \textbf{SelfInst} & \textbf{Dialog} & \textbf{Vicuna} & \textbf{Avg.} \\
\specialrule{1.0pt}{1.0pt}{1.0pt}

\multicolumn{7}{c}{\textit{Qwen1.5-1.8B} $\rightarrow$ \textit{GPT2-340M}} \\
\hline
Teacher      & 28.23 & 34.36 & 19.58 & 14.18 & 19.59 & 23.19 \\
\hline
SFT          & 23.11 & 13.03 & 9.09  & 8.00  & 14.89 & 13.62 \\
DSKD         & 25.43 & 17.18 & 11.29 & 8.90  & 15.08 & 15.58 \\
DSKDv2       & 25.08 & 16.73 & 9.61  & 8.57  & 15.18 & 15.03 \\
ALM          & 22.15 & 17.95 & 10.82 & 9.12  & 15.35 & 15.08 \\
SRA          & 22.41 & 24.32 & \textbf{13.21} & \textbf{11.05} & 16.42 & 17.48 \\
RKD          & 22.22 & 20.95 & 12.87 & 9.03  & 15.78 & 16.17 \\
E-SCOT       & 24.98 & 16.64 & 10.30 & 8.90  & 14.77 & 15.12 \\
\rowcolor{gray!15} \textbf{IMPACT} & \textbf{27.17} & \textbf{25.16} & 11.99 & 9.99  & \textbf{16.71} & \textbf{18.20} \\
\specialrule{1.0pt}{1.0pt}{1.0pt}

\multicolumn{7}{c}{\textit{Mistral-7B} $\rightarrow$ \textit{TinyLLaMA-1.1B}} \\
\hline
Teacher      & 32.15 & 36.88 & 25.44 & 14.67 & 20.43 & 25.91 \\
\hline
SFT          & 23.20 & 28.43 & 15.70 & 10.77 & 15.70 & 18.76 \\
DSKD         & 26.28 & 31.93 & 17.19 & 12.53 & 18.74 & 21.33 \\
DSKDv2       & 26.91 & 33.71 & 20.02 & 12.85 & 18.75 & 22.45 \\
ALM          & 24.18 & 29.25 & 16.22 & 12.44 & 16.80 & 19.78 \\
SRA          & 25.02 & 32.98 & 20.05 & \textbf{14.88} & \textbf{19.69} & 22.52 \\
RKD          & 22.23 & 28.34 & 16.63 & 10.68 & 17.30 & 19.04 \\
E-SCOT       & 26.46 & 29.83 & 16.15 & 11.86 & 17.77 & 20.42 \\
\rowcolor{gray!15} \textbf{IMPACT} & \textbf{27.35} & \textbf{34.03} & \textbf{21.09} & 13.26 & 19.09 & \textbf{22.97} \\

\specialrule{1.5pt}{1.5pt}{1.5pt}
\multicolumn{7}{c}{\textit{Qwen2.5-7B-Instruct} $\rightarrow$ \textit{OPT-2.7B}} \\
\hline
Teacher      & 28.49 & 39.87 & 24.67 & 16.86 & 20.48 & 26.07 \\
\hline
SFT          & 27.10 & 24.90 & 13.90 & 10.77 & 16.60 & 18.65 \\
DSKD         & 26.93 & 27.33 & 16.22 & 12.43 & 17.86 & 20.15 \\
DSKDv2       & 27.15 & 29.18 & 16.80 & 12.45 & 18.16 & 20.75 \\
ALM          & 25.75 & 25.65 & 14.52 & 12.95 & 16.68 & 19.11 \\
SRA          & 28.52 & 27.35 & \textbf{17.14} & 13.13 & 18.48 & 20.92 \\
RKD          & 26.93 & 28.05 & 14.99 & 12.64 & 17.33 & 19.99 \\
E-SCOT       & 27.59 & 27.17 & 15.40 & 12.40 & 17.57 & 20.03 \\
\rowcolor{gray!15} \textbf{IMPACT} & \textbf{28.80} & \textbf{30.42} & 17.01 & \textbf{13.49} & \textbf{18.79} & \textbf{21.70} \\
\bottomrule
\end{tabular}%

\caption{ROUGE-L scores (\%) averaged over 5 random seeds on several benchmarks for three teacher–student model pairs. Best scores are bolded.}
\label{tab:unified_distillation_results_1}
\end{table}
\paragraph{Datasets.} We conduct experiments on a range of instruction-following datasets. All datasets are preprocessed following the procedure in \citep{wan2024knowledgefusionlargelanguage}. For training, we perform knowledge distillation using the \textsc{Databricks-Dolly-15k} dataset. For evaluation, we report ROUGE-L scores on the Dolly test set and the four out-of-distribution instruction-following benchmarks: \textsc{Super-Natural-Instructions (S-NI)} \citep{wang2022benchmarking}, \textsc{Vicuna-Evaluation (VicunaEval)} \citep{chiang2023vicuna}, \textsc{Dialogsum (Dialog)} \citep{chen2021dialogsumreallifescenariodialogue}, and \textsc{Self-Instruct (SelfInst)} \citep{wang2023selfinstructaligninglanguagemodels}, with further details in the Appendix.

\paragraph{Training and Evaluation Settings.}
Our experiments focus on knowledge distillation between teacher and student models with distinct tokenizers and vocabularies. We consider GPT2 (120M, 340M, and 1.5B) \cite{radford2019language}, TinyLLaMA-1.1B \cite{zhang2024tinyllama}, and OPT-2.7B \cite{zhang2022optopenpretrainedtransformer} as student models. For GPT2-120M and GPT2-340M, the teacher is Qwen1.5-1.8B \citep{bai2023qwen}. For TinyLLaMA-1.1B, we use Mistral-7B \citep{Jiang2023Mistral7}, while Qwen2.5-7B-Instruct \citep{yang2024qwen2} is used for GPT2-1.5B and OPT-2.7B. For each baseline, we select the checkpoint maximizing validation ROUGE-L~\citep{lin-2004-rouge} due to its strong correlation with human judgment~\citep{wang2022benchmarking, gu2024minillmknowledgedistillationlarge}. Full details are in Appendix.

\paragraph{Baseline Methods.} We compare IMPACT against standard supervised fine-tuning (\textbf{SFT}) and a set of recent knowledge distillation methods designed for teacher--student pairs with mismatched tokenizers or vocabularies. Specifically, we consider \textbf{DSKD} \citep{zhang2024dualspaceknowledgedistillationlarge}, \textbf{DSKDv2} \citep{zhang2025dual}, \textbf{ALM} \citep{minixhofer2025alm}, \textbf{SRA} \citep{Dao2026SRA}, \textbf{ResidualKD} (\textbf{RKD}) \citep{On2026ResidualKD} and \textbf{E-SCOT} \citep{liu2026entropyaware}. These baselines provide a strong basis for evaluating whether IMPACT improves distillation under tokenizer and vocabulary mismatch. 
\subsection{Main Results}
\label{sec:main_results}

Table~\ref{tab:unified_distillation_results} and~\ref{tab:unified_distillation_results_1} summarize the performance of IMPACT against SFT and recent cross-tokenizer distillation baselines across five instruction-following benchmarks. Overall, IMPACT achieves the best average ROUGE-L score on all five teacher--student settings. The two settings using Qwen2.5-7B-Instruct as teacher, GPT2-1.5B and OPT-2.7B, both lead on four of the five benchmarks, trailing only on SelfInst by a comparable margin (to DSKDv2 and SRA, respectively). Qwen1.5-1.8B $\rightarrow$ GPT2-120M likewise leads on four of the five benchmarks (Dolly, S-NI, SelfInst, and Dialog), with SFT scoring highest on Vicuna. On the remaining two settings, Qwen1.5-1.8B $\rightarrow$ GPT2-340M and Mistral-7B $\rightarrow$ TinyLLaMA-1.1B, IMPACT attains the best average leading on three of the five benchmarks, with SRA obtaining the top score on the other two in each case. Taken together, these results indicate that IMPACT provides robust gains across diverse tokenizer-mismatched settings.

\subsection{GPT-Evaluation}

\begin{figure}[t!]
    \centering
    \includegraphics[width=1\linewidth]{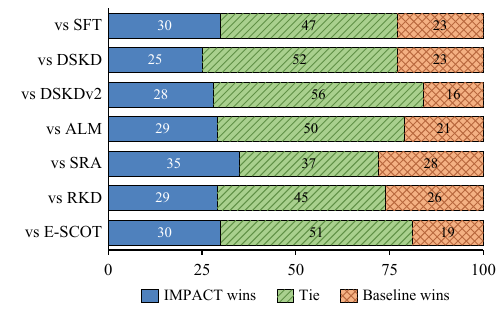}
    \caption{Pairwise preference rates (\%) for distilling Qwen1.5-1.8B to GPT2-120M, showing IMPACT wins, ties, and baseline wins under \texttt{gpt-5-mini}.}
    \label{fig:placeholder1}
\end{figure}

\begin{figure}[t!]
    \centering
    \includegraphics[width=1\linewidth]{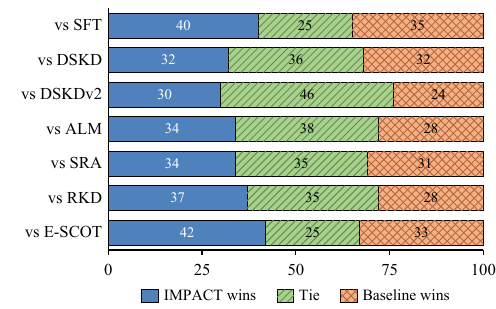}
    \caption{Pairwise preference rates (\%) for distilling Qwen2.5-7B-Instruct to GPT2-1.5B, showing IMPACT wins, ties, and baseline wins under \texttt{gpt-5-mini}.}
    \label{fig:placeholder2}
\end{figure}

To complement the ROUGE-L results, we employ \texttt{gpt-5-mini} as a pairwise judge to compare responses generated by IMPACT against those produced by each baseline. Using the fixed evaluation prompt shown in Appendix, we evaluate 100 randomly sampled instructions from the Dolly test set and report the proportions of IMPACT wins, ties, and baseline wins. As shown in Figures~\ref{fig:placeholder1} and~\ref{fig:placeholder2}, IMPACT is preferred more often than the baseline in all comparisons for Qwen1.5-1.8B $\rightarrow$ GPT2-120M, and in all but one comparison for Qwen2.5-7B-Instruct $\rightarrow$ GPT2-1.5B, where it ties DSKD in the number of wins. These results are consistent with the ROUGE-L findings and indicate that IMPACT generally yields responses that are at least as good as, and often preferred to, those of recent baselines.

\subsection{Integration with Recent Baselines}
\label{sec:baseline_integration}

To evaluate the generality of IMPACT beyond the DSKDv2-based instantiation used in our main results, we add the same objective to several recent distillation baselines. Table~\ref{tab:scalability_results} shows that this consistently improves the average performance of all baselines and yields gains on most individual benchmarks. These results suggest that the proposed loss complements a range of transfer mechanisms rather than depending on a specific base formulation. We report computational overhead for all method variants in Appendix.

\begin{table}[t!]
\centering
\renewcommand{\arraystretch}{1.1}
\setlength{\tabcolsep}{2pt}

\begin{tabular}{l|ccccc|c}
\toprule
\textbf{Methods} & \textbf{Dolly} & \textbf{S-NI} & \textbf{SelfInst} & \textbf{Dialog} & \textbf{Vicuna} & \textbf{Avg.} \\
\midrule
DSKD     & 25.38 & 25.82 & 16.10 & 12.19 & \textbf{16.84} & 19.27 \\
\rowcolor{gray!15} + \textbf{IMPACT}  & \textbf{26.72} & \textbf{29.80} & \textbf{17.77} & \textbf{13.59} & 16.78 & \textbf{20.93} \\
\midrule
DSKDv2   & 25.58 & 28.22 & \textbf{16.75} & 12.90 & 17.19 & 20.13 \\
\rowcolor{gray!15} + \textbf{IMPACT}  & \textbf{27.31} & \textbf{29.35} & 16.65 & \textbf{13.16} & \textbf{17.44} & \textbf{20.78} \\
\midrule
ALM      & 24.07 & 23.05 & 13.54 & 11.02 & 15.40 & 17.42 \\
\rowcolor{gray!15} + \textbf{IMPACT}  & \textbf{24.43} & \textbf{24.39} & \textbf{14.29} & \textbf{11.35} & \textbf{15.62} & \textbf{18.02} \\
\midrule
SRA      & 24.11 & 24.65 & 14.85 & \textbf{11.35} & 16.07 & 18.21 \\
\rowcolor{gray!15} + \textbf{IMPACT}  & \textbf{25.12} & \textbf{24.67} & \textbf{15.36} & 11.27 & \textbf{16.16} & \textbf{18.52} \\
\midrule
RKD      & 21.79 & 20.26 & \textbf{14.72} & 9.92  & 14.73 & 16.28 \\
\rowcolor{gray!15} + \textbf{IMPACT}  & \textbf{23.54} & \textbf{24.66} & 13.22 & \textbf{11.19} & \textbf{15.74} & \textbf{17.67} \\
\midrule
E-SCOT   & 25.46 & 24.92 & 14.84 & 12.27 & 16.15 & 18.73 \\
\rowcolor{gray!15} + \textbf{IMPACT}  & \textbf{25.72}  & \textbf{27.50} & \textbf{15.96} & \textbf{12.71} & \textbf{17.28} & \textbf{19.83} \\
\bottomrule
\end{tabular}
\caption{Generalizability of IMPACT applied to existing baselines for Qwen2.5-7B-Instruct $\rightarrow$ GPT2-1.5B.}
\label{tab:scalability_results}
\end{table}

\subsection{Similarity between Representation of Teacher and Student Model}
\begin{figure}[t!]
  \centering

  \begin{subfigure}{0.95\linewidth}
    \centering
    \includegraphics[width=0.95\linewidth]{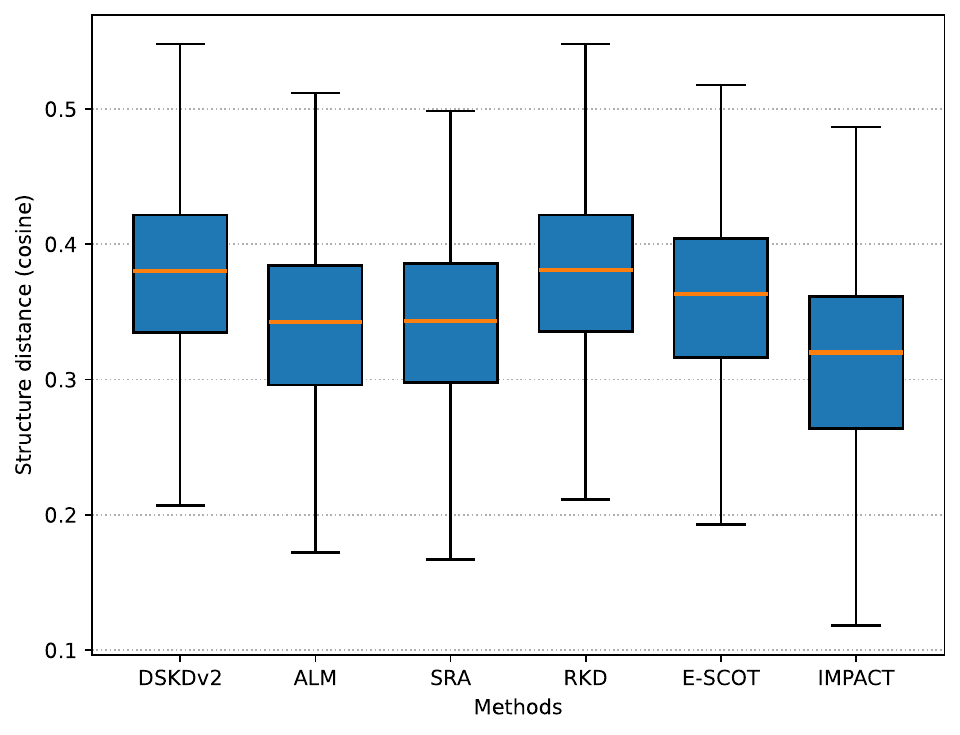}
  \end{subfigure}

  \begin{subfigure}{0.95\linewidth}
    \centering
    \includegraphics[width=0.95\linewidth]{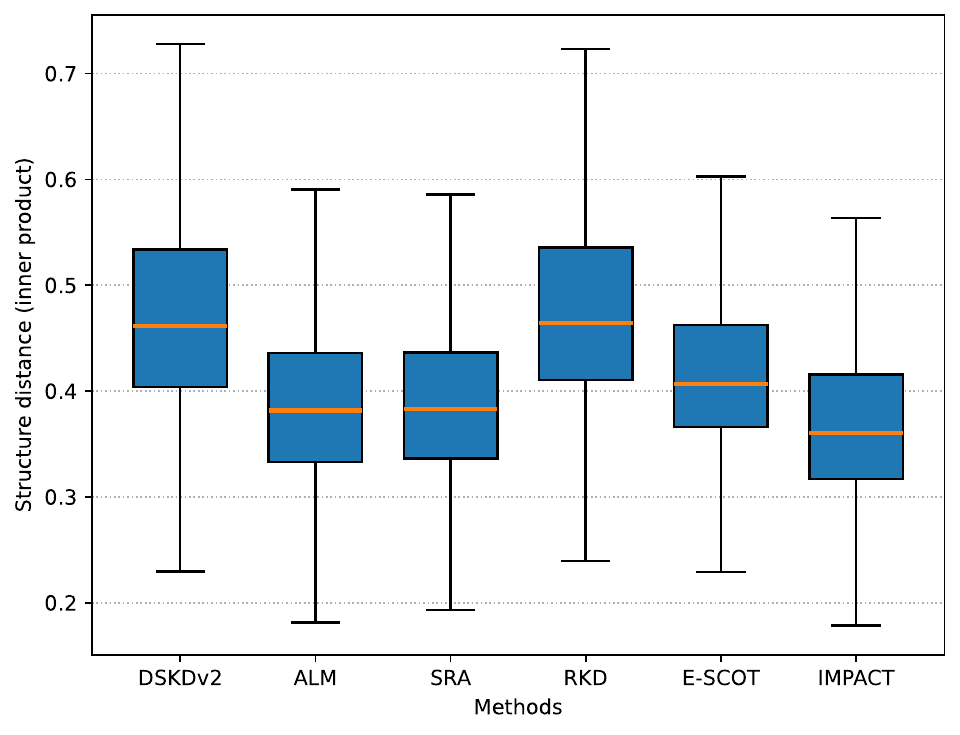}
  \end{subfigure}

  \caption{Teacher–student representation structure distance
  (cosine and normalized inner product; lower is better) for the Qwen2.5-7B-Instruct $\to$ GPT2-1.5B pair.}
  \label{fig:ts-structure-distance}

\end{figure}

To empirically compare token-level response patterns and examine whether the student preserves the teacher's representation structure, we adopt the approach proposed by \citet{zhang2024dualspaceknowledgedistillationlarge, zhang2025dual}. Because the teacher and student hidden states generally have different dimensionalities, we compare the cross-token structure rather than raw hidden vectors directly. Figure~\ref{fig:ts-structure-distance} reports the resulting structure distances using both cosine-based and normalized inner-product-based measures, where lower values indicate closer agreement with the teacher. Across both views, \textbf{IMPACT} achieves the lowest median distance among all methods, suggesting that it better preserves the teacher's token-to-token response structure. Further results for another teacher--student pair are in the Appendix.


\subsection{Ablation Study}

\begin{table}[t!]
\centering
\renewcommand{\arraystretch}{1.1}
\setlength{\tabcolsep}{1pt}

\begin{tabular}{l|ccccc|c}
\toprule
\textbf{Strategy} & \textbf{Dolly} & \textbf{S-NI} & \textbf{SelfInst} & \textbf{Dialog} & \textbf{Vicuna} & \textbf{Avg.} \\
\specialrule{1.0pt}{1.0pt}{1.0pt}

\multicolumn{7}{c}{\textit{Qwen1.5-1.8B} $\rightarrow$ \textit{GPT2-340M}} \\
\hline
$K$ random       & 24.97 & 17.66 & 11.17 & 8.65 & 15.58 & 15.61 \\
$K$ first layers & 24.98 & 19.55 & 11.26 & 8.02 & 15.48 & 15.86 \\
$K$ last layers  & 25.25 & 17.17 & 10.93 & 8.76 & 15.25 & 15.47 \\
$\text{IMPACT}\ (\mathrm{PPL})$ & 25.30 & 18.36 & 10.52 & 9.11 & 15.02 & 15.66 \\
$\text{IMPACT}\ (\mathrm{uni.})$ & 24.75 & 19.40 & 10.43 & 9.47 & 15.20 & 15.85 \\
$\text{IMPACT}\ (\mathrm{BI})$    & \textbf{27.17} & \textbf{25.16} & \textbf{11.99} & \textbf{9.99} & \textbf{16.71} & \textbf{18.20} \\
\bottomrule
\end{tabular}
\caption{Impact of chosen layers on instruction-following performance. Best scores are bolded.}
\label{tab:IMPAC_layers}
\end{table}
\paragraph{Impact of Layer Selection Strategies.}
We compare BI-based selection against several top-$K$ alternatives: random layers, the first $K$ layers, the last $K$ layers, and layers ranked by perplexity (PPL), a common criterion in pruning studies~\citep{frantar2023sparsegpt, zhong2024blockpruner}. For the first three strategies, we set $K=4$ and apply uniform weighting to the selected layers; for PPL-based selection, we use the same weighting scheme as BI. Table~\ref{tab:IMPAC_layers} shows that BI-based selection achieves the best results across all five datasets, outperforming the strongest baseline by 2.34 points. With uniform weights, BI selection averages 15.85, close to the first $K$ layers; BI weighting raises the average to 18.20.

\paragraph{Impact of Layer Alignment.}
To assess layer alignment, we compare IMPACT against one-to-one alignment by relative depth, ALP-KD's one-to-all alignment~\citep{Passban2021ALPKD}, and RAIL-KD-style random intermediate-layer alignment. Table~\ref{tab:align_selection} shows IMPACT wins on four of the five benchmarks, trailing only on SelfInst, confirming that selectively transferring from informative teacher layers outperforms fixed or random alignment. We analyze $\lambda_{\mathrm{IMPACT}}$ sensitivity and further compare our boundary-interpolated alignment against alternative strategies in Appendix.

\begin{table}[t!]
\centering
\footnotesize
\renewcommand{\arraystretch}{1.15}
\setlength{\tabcolsep}{2pt}

\begin{tabular}{l|ccccc|c}
\toprule
\textbf{Strategy} & \textbf{Dolly} & \textbf{S-NI} & \textbf{SelfInst} & \textbf{Dialog} & \textbf{Vicuna} & \textbf{Avg.} \\
\specialrule{1.0pt}{1.0pt}{1.0pt}

\multicolumn{7}{c}{\textit{Qwen2.5-7B-Instruct} $\rightarrow$ \textit{OPT-2.7B}} \\
\hline
Uniform (1--1)  & 28.08 & 29.96 & 17.25 & 13.19 & 18.45 & 21.39 \\
ALP-KD (1--all) & 28.15 & 29.79 & 17.05 & 13.06 & 18.45 & 21.30 \\
RAIL-KD (1--r)  & 28.27 & 29.63 & \textbf{17.33} & 13.17 & 18.35 & 21.35 \\
\rowcolor{gray!15} \textbf{IMPACT}          & \textbf{28.80} & \textbf{30.42} & 17.01 & \textbf{13.49} & \textbf{18.79} & \textbf{21.70} \\
\bottomrule
\end{tabular}
\caption{Comparison of alignment strategies. Uniform (1--1): one-to-one mapping by depth. ALP-KD (1--all): one-to-all alignment. RAIL-KD (1-random): random intermediate layer alignment.}
\label{tab:align_selection}
\end{table}

\paragraph{Analysis of Vocabulary Projection Initialization. }
\label{sec:appendix_projection}

Since IMPACT relies on a projection initialized from the overlapping teacher--student vocabulary, we examine whether this initialization is beneficial in practice. We compare the default initialization used in IMPACT against three runs with randomly initialized projections, using different random seeds in the Qwen1.5-1.8B $\rightarrow$ GPT2-340M setting. Table~\ref{tab:projection_init} shows that the initialized projection gives the highest average ROUGE-L score and performs particularly well on Dolly, SelfInst, and S-NI. Although individual random runs are occasionally competitive on Vicuna or Dialog, the overlap-based initialization is clearly more reliable overall, supporting its use as the default choice in IMPACT. We further test the robustness of this initialization under restricted vocabulary overlap in Appendix.
\begin{table}[t!]
\centering
\renewcommand{\arraystretch}{1.15}
\setlength{\tabcolsep}{2pt}

\begin{tabular}{l|ccccc|c}
\toprule
\textbf{Projection} & \textbf{Dolly} & \textbf{S-NI} & \textbf{SelfInst} & \textbf{Dialog} & \textbf{Vicuna} & \textbf{Avg.} \\
\midrule
Run 1 & 25.35 & 20.46 & 9.65 & 8.80 & \textbf{17.12} & 16.28 \\
Run 2 & 25.77 & 20.58 & 10.67 & 9.18 & 15.96 & 16.43 \\
Run 3 & 26.06 & 20.88 & 9.74 & 8.34 & 16.82 & 16.37 \\
\rowcolor{gray!15} \textbf{IMPACT} & \textbf{27.17} & \textbf{25.16} & \textbf{11.99} & \textbf{9.99} & 16.71 & \textbf{18.20} \\
\bottomrule
\end{tabular}

\caption{Effect of vocabulary projection initialization for Qwen1.5-1.8B $\rightarrow$ GPT2-340M. Runs 1--3 use random initialization with different seeds.}
\label{tab:projection_init}
\end{table}



\section{Conclusion}
CTKD remains challenging because the teacher and student differ not only in output space, but also in how they segment the same raw text and how their internal computations are distributed across depth. IMPACT addresses these challenges through three complementary components: a vocabulary projection initialized from overlapping tokens, BI-based selection and reweighting of informative teacher layers, and a boundary-interpolated prefix increment alignment objective that matches student tokens to the teacher's contextual updates over the same text intervals. Experiments on instruction-following benchmarks show consistent gains over strong CTKD baselines, confirming the value of both layer importance and interval-level contextual alignment.

\section*{Acknowledgments}
This project is funded by Vietnam National Foundation for Science and Technology Development (NAFOSTED) under grant number 102.05-2025.16.

\small
\bibliography{aaai2027}


\end{document}